\documentclass[11pt,a4paper]{article}

\usepackage[margin=1in]{geometry}
\usepackage[T1]{fontenc}
\usepackage{lmodern}
\usepackage{amsmath,amssymb,amsthm}
\usepackage{graphicx}
\usepackage{booktabs}
\usepackage{hyperref}
\usepackage{xcolor}
\usepackage{caption}
\usepackage{microtype}
\usepackage{xurl}
\usepackage{makecell}
\hypersetup{
  colorlinks=true,
  linkcolor=blue!60!black,
  citecolor=blue!60!black,
  urlcolor=blue!60!black
}

\title{\textbf{QuadGlyph-JEPA: Visual Market Encodings, Matched Pretraining Controls, and an Empirical Test of Target Alignment on Listed Equities}}

\author{
  Mohan Reddy\\
  Stanford University
}
\date{December 2026}

\begin{document}
\maketitle

\begin{abstract}
Near a trailing price high, a stock may be absorbing supply ahead of a sustained breakout or forming a thin-liquidity bull trap, and conventional scalar indicators often score the two situations alike. Image-based encoders and joint-embedding predictive architectures (JEPAs) are proposed as a way to separate such regimes, yet whether the self-supervised alignment between context and target actually adds predictive value in equity markets has not been isolated under controlled conditions. We study QuadGlyph-JEPA, a patch-mixer encoder pretrained to predict the embedding of one quadrant of a deterministic four-quadrant market image from the other three. Six arms share the architecture, epoch budget, 25 numerical features, and random seeds, and differ only in the pretraining signal: the example's own target, a shuffled target, the minibatch-mean target, variance-covariance regularization alone, supervised training alone, and a numerical-feature model. Each arm drives a self-financing share-and-cash portfolio on 100 exchange-listed U.S.\ equities from September 2024 to December 2026, and the representations are further probed on an external panel of 30 non-U.S.\ ADRs. The numerical model earns the highest primary-panel return among the arms ($+22.6\%$, Sharpe $0.88$), although equal-weight buy-and-hold of the same stocks earns more ($+30.4\%$, Sharpe $0.78$). The aligned JEPA earns $+3.0\%$, trails the shuffled control ($+10.4\%$; block-bootstrap 95\% interval for the difference $[-15.9\%, -0.3\%]$), and falls at the 15th percentile of random entry on the same number of near-highs. Its learned predictor does not beat a constant training-mean target on held-out data, so the aligned objective reduces in practice to centroid prediction. Under a pre-registered protocol, bootstrap intervals exclude an alignment gain of $0.020$ ROC-AUC on all three panels. A planted-signal simulation with the same loss weights recovers an alignment benefit of $+0.036$ ROC-AUC that shrinks as numerical features become redundant. On daily listed-equity data, example-level target pairing adds no detectable value, even though the same procedure detects a shared factor when one is present.
\end{abstract}



\section{Introduction}
Distinguishing sustained breakouts from thin-liquidity bull traps near trailing resistance is a concrete decision problem in empirical equity modeling. Prior studies apply CNNs to rasterized OHLC candlestick images~\cite{jiang2023reimagining} or apply joint-embedding predictive architectures directly to equity panels~\cite{mahns2026finjepa,wang2026finjepa}. When visual JEPA representations are evaluated under realistic, self-financing portfolio accounting, three narrow, falsifiable questions determine both their economic and methodological value:
\begin{enumerate}
    \item \textbf{Investable Performance on 100\% Listed Equities:} Excluding all modeled or pre-IPO histories and enforcing a strictly self-financing share-and-cash ledger (zero implicit daily rebalancing), how do two-stage visual fusion models compare against a deterministic model fitted on all 25 underlying numerical features across account returns, executed fills, payoff per fill, and Sharpe ratio?
    \item \textbf{Mechanism Decomposition via Matched Controls:} Holding architecture, total epoch budget (18 epochs), 25 numerical inputs, PCA fusion, and random seeds identical across shared checkpoints, how does example-level Q1--Q3 $\to$ Q4 pairing (\texttt{Aligned-Q4}) compare against \texttt{Shuffled-Q4}, \texttt{Minibatch-Mean-Q4} (exact expected-gradient counterpart of shuffling), \texttt{VICReg-Only Stage 1} (zero prediction loss), and \texttt{Matched-Update Supervised} (18 Stage-2 epochs)?
    \item \textbf{Direct Real-Data vs.\ Planted-Signal Alignment Test:} Does crossing pretraining arm with the presence or absence of the 25 numerical features on frozen Stage-1 checkpoints show an alignment advantage in Visual-Only mode on real listed equities, and does the exact same architecture and loss weighting detect alignment when a relevant shared factor is planted synthetically?
\end{enumerate}

All portfolio and probe results come from a single clean 100-listed-equity pipeline whose checkpoints are shared across Tables~\ref{tab:unified_portfolio}--\ref{tab:redundancy_interaction} and Figure~\ref{fig:unified_eq}. The architectural controls in Table~\ref{tab:q4_controls} and Figure~\ref{fig:vicreg_rankme} are computed on a checkpoint trained with the same clean recipe. Every arm is benchmarked against equal-weight buy-and-hold and against random entry on the same number of near-highs (Table~\ref{tab:benchmarks}), and a separate planted-signal study (Figure~\ref{fig:planted_interaction}) serves as a positive control. Scripts, ledgers, and the pre-registered protocol are listed in the Data and Code Availability statement; production latency is reported in Appendix~\ref{sec:inference}.

\section{Related Work}
\paragraph{Visual Equity Models.} Chart-based prediction has a long empirical record, from simple technical trading rules~\cite{brock1992simple} to kernel-regression detection of geometric chart patterns~\cite{lo2000foundations}, and machine-learning predictors now set the benchmark for cross-sectional return forecasting~\cite{gu2020empirical}. Jiang et al.~\cite{jiang2023reimagining} show that CNNs on OHLC bar images extract predictive return signals across horizons, though raw candlestick charts depend on calendar-time spacing and aspect ratio conventions. Our Four-Quadrant Composite Glyph encodes normalized phase-space velocity, multi-scale wavelet phase, space-filling temporal locality~\cite{hilbert1891ueber}, and Amihud liquidity stiffness~\cite{amihud2002illiquidity}.

\paragraph{Joint-Embedding Predictive Architectures.} I-JEPA~\cite{assran2023ijepa} predicts masked target-block embeddings from context blocks in latent space rather than pixel space. VICReg~\cite{bardes2022vicreg} prevents dimensional collapse via variance floors and off-diagonal covariance penalties on pre-normalized embeddings, while \texttt{RankMe}~\cite{garrido2023rankme} measures effective rank. Financial JEPA work has grown quickly. Mahns et al.~\cite{mahns2026finjepa} learn daily market-state embeddings for U.S.\ equities and find them strongly associated with second-moment structure and only weakly with direction. Fin-JEPA~\cite{wang2026finjepa} learns latent representations of daily per-stock features, STOCK-JEPA~\cite{luo2026stockjepa} predicts latent revisions relative to a point-in-time financial prior, and MC-JEPA~\cite{wang2026mcjepa} conditions prediction on the realized market factor. In a large comparison of supervised and self-supervised encoders on U.S.\ equities, Merchant et al.~\cite{merchant2026worldmodeling} find that supervised models still dominate on core forecasting tasks while self-supervised encoders better capture latent structure. Our six-arm matched control design and $2\times 4$ frozen interaction test directly isolate whether example-level target pairing contributes beyond variance/covariance regularization and target-centroid prediction.

\paragraph{Microstructure and Validation.} L\'opez de Prado~\cite{lopezdeprado2018advances} formalizes volume/dollar clocks, triple-barrier labeling, and purged/embargoed validation. Rough-path Depth-2 L\'evy areas~\cite{chevyrev2016primer} quantify lead--lag asymmetry between price and signed flow. Because many specifications are compared on one sample, we report deflated Sharpe ratios~\cite{bailey2014deflated} in the spirit of multiple-testing corrections for return predictors~\cite{harvey2016cross}, use moving-block resampling for serially dependent returns~\cite{kunsch1989jackknife,politis1994stationary}, and frame the pre-registered representation test as a one-sided non-superiority test~\cite{schuirmann1987comparison}.

\section{Listed-Only Universe, NYSE Folds, and Composite Glyphs}
\label{sec:encodings}

\subsection{Universe Provenance Audit, Half-Open Folds, and Barrier Formula}
Auditing all 101 securities in the source database reveals one modeled pre-IPO series (\texttt{ANT}, synthesized from private valuation anchors prior to its November 19, 2026 Nasdaq listing). We exclude \texttt{ANT} completely before constructing any windows, labels, normalizers, or features. After excluding \texttt{ANT}, \textbf{zero weekend or NYSE holiday records exist} across the remaining \textbf{100 exchange-listed NYSE/NASDAQ equities} (99 equities starting by January 2021 plus \texttt{CEG}, whose price history begins with when-issued trading on January 19, 2022 ahead of regular-way Nasdaq trading on February 2, 2022 following its spin-off from Exelon, more than 31 months before Fold 1 begins). Per-security provenance, bar ranges, decision counts, hit counts, and seed-42 fills are included in the replication files.

We partition the 100 listed equities into \textbf{76 primary equities} (used for walk-forward training and out-of-sample evaluation) and \textbf{24 disjoint cross-sectional transfer equities} (semiconductor/AI and large-cap technology peers; zero bars ever used in any training split, evaluated over the exact same market dates). Using lookback $L=64$, horizon $H=20$, and stride $6$, strict \textbf{half-open calendar-date folds} yield $6{,}914$ primary OOS decisions ($1{,}629$ eligible near-highs; $289$ strict $+5\sigma$ upper-barrier hits) and $2{,}184$ transfer OOS decisions ($477$ eligible near-highs; $122$ strict upper-barrier hits):
\begin{itemize}
    \item \textbf{Fold 1:} $[\text{2024-09-09}, \text{2025-11-18})$ ($300$ NYSE sessions): $3{,}800 = 76\times 50$ primary rows ($923$ near-highs across $60$ unique dates, max $55$ on one date) and $1{,}200 = 24\times 50$ transfer rows ($277$ near-highs across $40$ dates); train $t_{\text{end}} < \text{2024-08-10}$.
    \item \textbf{Fold 2:} $[\text{2025-11-18}, \text{2026-06-09})$ ($138$ NYSE sessions): $1{,}748 = 76\times 23$ primary rows ($401$ near-highs across $23$ unique dates, max $42$ on one date) and $552 = 24\times 23$ transfer rows ($152$ near-highs across $21$ dates); train $t_{\text{end}} < \text{2025-10-19}$.
    \item \textbf{Fold 3:} $[\text{2026-06-09}, \text{2026-11-04})$ ($103$ NYSE sessions): $1{,}366 = 74\times 18 + 2\times 17$ primary rows (\texttt{CEG} and \texttt{TECH} each contribute one fewer stride-6 decision; $305$ near-highs across $24$ unique dates, max $30$ on one date) and $432 = 24\times 18$ transfer rows ($48$ near-highs across $12$ dates); train $t_{\text{end}} < \text{2026-05-10}$.
\end{itemize}
All OOS near-high outcomes settle by 2026-12-02, spanning exactly \textbf{$560$ inclusive NYSE trading sessions} (2024-09-10 first open entry through 2026-12-02 final close exit; 813 calendar days). A window at bar $t$ meets the near-20-bar-high eligibility rule iff $c_t \ge 0.992 \max_{u \in [t-20, t]} c_u$. Both training and evaluation use identical horizon-scaled close-path barriers at $H = 20$ sessions with the implemented $0.008$ Yang--Zhang volatility floor:
\begin{equation}
  \tilde{\sigma}_{\text{YZ},t} = \max\!\left(\hat{\sigma}_{\text{YZ},t},\, 0.008\right), \qquad
  B_+ = c_t\!\left(1 + 5.0\,\tilde{\sigma}_{\text{YZ},t}\right), \qquad
  B_- = c_t\!\left(1 - 2.0\,\tilde{\sigma}_{\text{YZ},t}\right),
  \label{eq:barriers}
\end{equation}
where $\hat{\sigma}_{\text{YZ},t}$ is 1-bar Yang--Zhang volatility~\cite{yang2000drift} scaled by $\sqrt{H/5} = 2.0$ from $+2.5\sigma / -1.0\sigma$ 5-bar units. For portfolio scoring and Stage-2 training, the broad binary label sets $y_+ = 1$ on \texttt{upper\_first} or \texttt{timeout\_pos} ($c_{t+20} > c_t$ without hitting either barrier). Distinctly, our primary representation endpoint in Section~\ref{sec:mechanism} and the executed-fill precision column in Table~\ref{tab:unified_portfolio} evaluate \textbf{strict $+5\sigma$ \texttt{upper\_first} hits} (timeouts coded as $0$).

\subsection{Composite Glyph Rendering}
\begin{figure}[t]
  \centering
  \includegraphics[width=\textwidth]{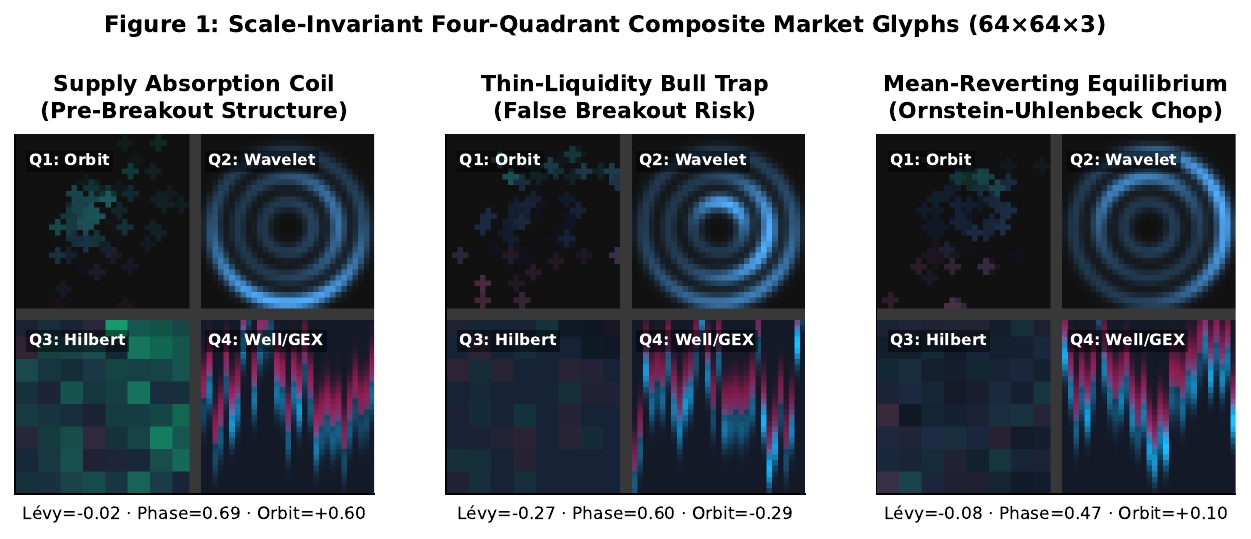}
  \caption{Scale-invariant $64\times 64\times 3$ Four-Quadrant Composite Market Glyphs for three synthetic regimes: Supply Absorption Coil (left), Thin-Liquidity Bull Trap (center), and Ornstein--Uhlenbeck Chop (right).}
  \label{fig:glyph_gallery}
\end{figure}

From rolling $W=20$-bar $\hat{\sigma}_{\text{YZ},\tau}$ and $\text{VWAP}_\tau$, we compute dimensionless price $\tilde{p}_\tau$, velocity $\dot{p}_\tau$, signed flow $f_\tau$, Amihud stiffness $\kappa_\tau$, absorption $\alpha_\tau$, and Depth-2 L\'evy Area~\cite{chevyrev2016primer}, rendering each 64-bar window into a deterministic $64\times 64\times 3$ Four-Quadrant Composite Glyph (Figure~\ref{fig:glyph_gallery}): Q1 (Phase-Ribbon Orbit), Q2 (Cymatic Wavelet Mandala), Q3 (Hilbert Mosaic), and Q4 (Potential-Well Contour Map). All offline backtests set historical dealer gamma identically to zero ($\text{GEX}_{\text{sign}} = 0.0$).

\section{QuadGlyph-JEPA Architecture and Six-Arm Matched Design}
\label{sec:architecture}
An input glyph $G \in \mathbb{R}^{64\times 64\times 3}$ is split into $64$ non-overlapping $8\times 8\times 3$ patches and encoded by a spatial \texttt{PatchMixerEncoder}~\cite{tolstikhin2021mlpmixer} with learnable 2D positional embeddings $E_{\text{pos}} \in \mathbb{R}^{64\times 128}$, cross-patch token mixing (masked tokens zeroed prior to mixing), channel mixing, and pre-normalized projection $z_{\mathrm{raw}} \in \mathbb{R}^{64}$.

Inside the identical \texttt{Numeric(25) + PCA-12 + Platt-Calibrated Logistic} fusion pipeline ($C=0.05$, 80/20 inner chronological split per fold, causal training threshold $\tau_{0.90}$), we evaluate six matched arms from shared checkpoints and paired random seeds (\texttt{42, 102, 202}):
\begin{enumerate}
    \item \textbf{Numeric(25) Baseline:} Deterministic calibrated logistic model on the 25 underlying numerical features alone.
    \item \textbf{Matched-Update Supervised (18 S2):} Skips Stage 1 and trains for 18 Stage-2 epochs (matched total epoch budget) with triple-barrier BCE, 20-bar-high triplet margin loss, and pre-normalized VICReg ($\gamma = 1.0$, $\lambda_{\text{vic}} = 0.5$).
    \item \textbf{VICReg-Only Stage 1 (10 S1 + 8 S2):} 10 Stage-1 epochs optimizing solely pre-normalized VICReg (prediction loss identically zero), followed by 8 Stage-2 epochs.
    \item \textbf{Minibatch-Mean-Q4 (10 S1 + 8 S2):} 10 Stage-1 epochs predicting the unnormalized minibatch target mean $m = \frac{1}{B}\sum_{j=1}^B z_j$ plus VICReg, followed by 8 Stage-2 epochs.
    \item \textbf{Shuffled-Q4 Control (10 S1 + 8 S2):} 10 Stage-1 epochs predicting randomly permuted Q4 targets $z_{\pi(i)}$ within each minibatch plus VICReg, followed by 8 Stage-2 epochs.
    \item \textbf{Aligned-Q4 JEPA (10 S1 + 8 S2):} 10 Stage-1 epochs predicting each example's own masked Q4 target $z_i$ plus VICReg, followed by 8 Stage-2 epochs.
\end{enumerate}

\section{Empirical Results: Architectural Controls and Self-Financing Replay}
\label{sec:results}

\subsection{Spatial, Mask-Invariance, Q4 Target, and VICReg Controls}
\label{sec:controls}
\begin{figure}[t]
  \centering
  \includegraphics[width=0.62\textwidth]{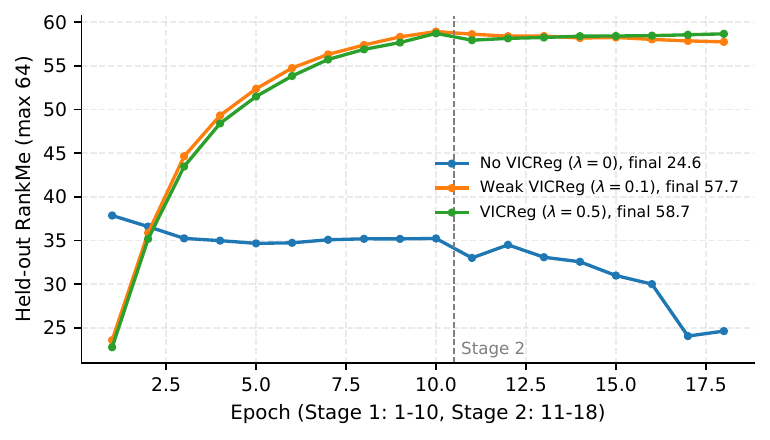}
  \caption{Held-out effective rank (\texttt{RankMe}, maximum 64) of context embeddings across 10 Stage-1 and 8 Stage-2 epochs for pre-normalized VICReg weights $\lambda \in \{0, 0.1, 0.5\}$ ($\gamma = 1.0$ on $z_{\mathrm{raw}} \in \mathbb{R}^{64}$). Clean checkpoint, \texttt{Aligned-Q4}, seed 42, Fold 3; 512 held-out glyphs.}
  \label{fig:vicreg_rankme}
\end{figure}

All controls in this subsection use a checkpoint trained with the clean recipe: the \texttt{Aligned-Q4} arm, seed 42, trained on the $16{,}367$ primary windows that end more than 30 days before Fold 3 and evaluated on the $1{,}366$ Fold-3 decisions. Shuffling the 16 patches strictly \textit{within} each $4\times 4$ quadrant reduces the mean cosine similarity of full-glyph embeddings to $0.5036$ ($L_2 = 0.9907$), so the encoder is sensitive to spatial layout inside each quadrant. Replacing the masked Q4 pixels with uniform noise while holding Q1--Q3 fixed leaves the context embedding unchanged (maximum absolute change $0.0$), confirming that the context encoder cannot see the target. Pre-normalized VICReg keeps held-out \texttt{RankMe} at $58.66/64$ after both stages, against $57.74$ at weight $0.1$ and $24.61$ with no VICReg (Figure~\ref{fig:vicreg_rankme}). Table~\ref{tab:q4_controls} reports held-out Q4 target error, which Section~\ref{sec:q4info} interprets.

\begin{table}[t]
\centering
\caption{Held-out Q4 target prediction controls on the clean checkpoint (\texttt{Aligned-Q4}, seed 42, Fold 3, after Stage 1; $n_{\text{train}} = 16{,}367$, $n_{\text{held-out}} = 1{,}366$; $d = 64$; $\|\bar{\mu}_{\text{train}}\|_2 = 0.9613$; held-out target variance per dimension $0.001179$).}
\label{tab:q4_controls}
\small
\setlength{\tabcolsep}{4pt}
\begin{tabular}{lcc}
\toprule
\textbf{Q4 Target Predictor} & \textbf{Held-Out Q4 MSE} & \textbf{\makecell{Learned Predictor\\Reduction vs.\ Row}} \\
\midrule
Identity ($z_{\text{ctx}} \to z_{\text{tgt}}$) & 0.028979 & $+95.87\%$ \\
Training-mean constant ($\bar{\mu}_{\text{train}}$) & 0.001183 & $-1.26\%$ \\
Shuffled-input predictor ($g_\phi(z_{\text{ctx}})$, rows permuted) & 0.001235 & $+3.04\%$ \\
\textbf{Learned predictor ($g_\phi(z_{\text{ctx}})$)} & \textbf{0.001198} & -- \\
\bottomrule
\end{tabular}
\end{table}

\subsection{Self-Financing Share-and-Cash Portfolio Replay on 100 Listed Equities}
To eliminate implicit daily rebalancing, we simulate an exact \textbf{self-financing share-and-cash account} across all $560$ NYSE sessions (2024-09-10 open through 2026-12-02 close, starting with $\$100{,}000$ cash and $0$ shares, max 10 overlapping 20-session slots, $0\%$ idle cash interest). Because the market ingestor stores split- and dividend-adjusted OHLC prices (\texttt{auto\_adjust=True}), reported share quantities are in adjusted-price units. On entry open $t+1$ (allocated by descending calibrated score with lexicographic ticker tie-breaking), each new slot receives $\text{notional} = \min(\text{cash},\, 0.10 \times \text{NAV}_{t})$, pays a 5 bps entry fee, buys exact shares $= (\text{notional} - \text{fee}) / \text{open}_{t+1}$, and holds those exact shares unchanged through exit close $t+20$ (zero hidden turnover), when shares are liquidated at $\text{close}_{t+20}$ less a 5 bps exit fee. Daily wealth equals $\text{cash}_t + \sum_j \text{shares}_j \cdot \text{close}_{j,t}$. Sharpe ratios are annualized as $\sqrt{252}\,\bar{r}/s_r$ from the 560 daily NAV returns with a zero risk-free rate; idle cash also earns zero, so reported Sharpe ratios are conservative relative to an excess-return definition. Per-seed daily NAV series, executed share, cost, and profit records, and reconciled per-ticker totals are included in the replication files.

\paragraph{Bootstrap Estimand and High-Precision Sensitivity.} Table~\ref{tab:unified_portfolio} reports the arithmetic mean and standard deviation of the three seed-specific terminal metrics. For multi-seed paired uncertainty intervals, we form the daily-rebalanced equal-weight 3-seed portfolio return path $\bar{r}_{p,t} = \frac{1}{3}\sum_{s \in \{42,102,202\}} r_{p,s,t}$ on each NYSE session $t$, draw \textbf{100,000} shared sequences of 20-session moving blocks~\cite{kunsch1989jackknife} (truncated to 560 sessions, with 10- and 40-session block-length sensitivity checks), compound both compared paths on identical resampled dates, and take 2.5\% and 97.5\% percentile endpoints. All intervals reported in this section come from the 100,000-draw calculation.

\begin{table}[t]
\centering
\caption{Clean Self-Financing Share-and-Cash Portfolio Replay on 100\% Exchange-Listed Equities (560 NYSE Sessions, 2024-09-10 to 2026-12-02, Synthetic ANT Excluded; 3-Seed Mean $\pm$ Std, Causal $\tau_{0.90}$, Max 10 Overlapping 20-Session Slots, Zero Daily Rebalancing, 5 bps/Side).}
\label{tab:unified_portfolio}
\footnotesize
\setlength{\tabcolsep}{4pt}
\begin{tabular}{lcccccc}
\toprule
\textbf{Model} & \textbf{\makecell{Fills/\\Triggers}} & \textbf{\makecell{Fill $+5\sigma$\\Hit Rate}} & \textbf{\makecell{Mean\\Fill}} & \textbf{\makecell{Fixed\\\$10k P\&L}} & \textbf{\makecell{Self-Financing\\Net Return}} & \textbf{Sharpe} \\
\midrule
\multicolumn{7}{l}{\textit{Panel A: Primary universe (76 equities, 1,629 near-highs, 3 folds)}} \\
Numeric(25) Baseline & 136/254 & 13.2\% & +1.57\% & \$+21.3k & +22.6\% $\pm$ 0.0 & 0.88 $\pm$ 0.00 \\
Matched-Update Supervised & 53/56 & 16.1\% & +0.13\% & \$+1.2k & +1.1\% $\pm$ 5.5 & 0.10 $\pm$ 0.41 \\
VICReg-Only Stage 1 & 109/144 & 17.7\% & +0.82\% & \$+9.2k & +9.6\% $\pm$ 12.9 & 0.48 $\pm$ 0.61 \\
Minibatch-Mean-Q4 & 112/148 & 15.8\% & +0.83\% & \$+9.5k & +9.8\% $\pm$ 12.8 & 0.44 $\pm$ 0.51 \\
Shuffled-Q4 Control & 107/144 & 17.9\% & +0.97\% & \$+10.6k & +10.4\% $\pm$ 3.2 & 0.50 $\pm$ 0.13 \\
\textbf{Aligned-Q4 JEPA} & 108/142 & 16.6\% & +0.34\% & \$+3.7k & +3.0\% $\pm$ 2.9 & 0.19 $\pm$ 0.13 \\
\midrule
\multicolumn{7}{l}{\textit{Panel B: Cross-sectional transfer (24 disjoint equities, 477 near-highs, no retraining)}} \\
Numeric(25) Baseline & 90/146 & 23.3\% & +6.40\% & \$+57.6k & +63.1\% $\pm$ 0.0 & 1.33 $\pm$ 0.00 \\
Matched-Update Supervised & 18/18 & 33.0\% & +7.95\% & \$+14.5k & +15.2\% $\pm$ 7.0 & 1.19 $\pm$ 0.30 \\
VICReg-Only Stage 1 & 57/69 & 23.2\% & +7.55\% & \$+43.3k & +50.5\% $\pm$ 13.9 & 1.41 $\pm$ 0.20 \\
Minibatch-Mean-Q4 & 52/60 & 26.4\% & +10.16\% & \$+53.1k & +61.3\% $\pm$ 12.6 & 1.65 $\pm$ 0.19 \\
Shuffled-Q4 Control & 55/64 & 22.4\% & +7.35\% & \$+40.3k & +45.7\% $\pm$ 17.1 & 1.23 $\pm$ 0.31 \\
\textbf{Aligned-Q4 JEPA} & 54/62 & 20.4\% & +6.36\% & \$+34.2k & +37.2\% $\pm$ 8.9 & 1.29 $\pm$ 0.25 \\
\bottomrule
\end{tabular}
\par\vspace{2pt}\raggedright\footnotesize\textit{Note:} Pretrained arms use 10 Stage-1 + 8 Stage-2 epochs; Matched-Update Supervised uses 18 Stage-2 epochs. Fill counts, hit rates, and dollar profits are 3-seed means; return and Sharpe are 3-seed mean $\pm$ std.
\end{table}

\begin{figure}[t]
  \centering
  \includegraphics[width=\textwidth]{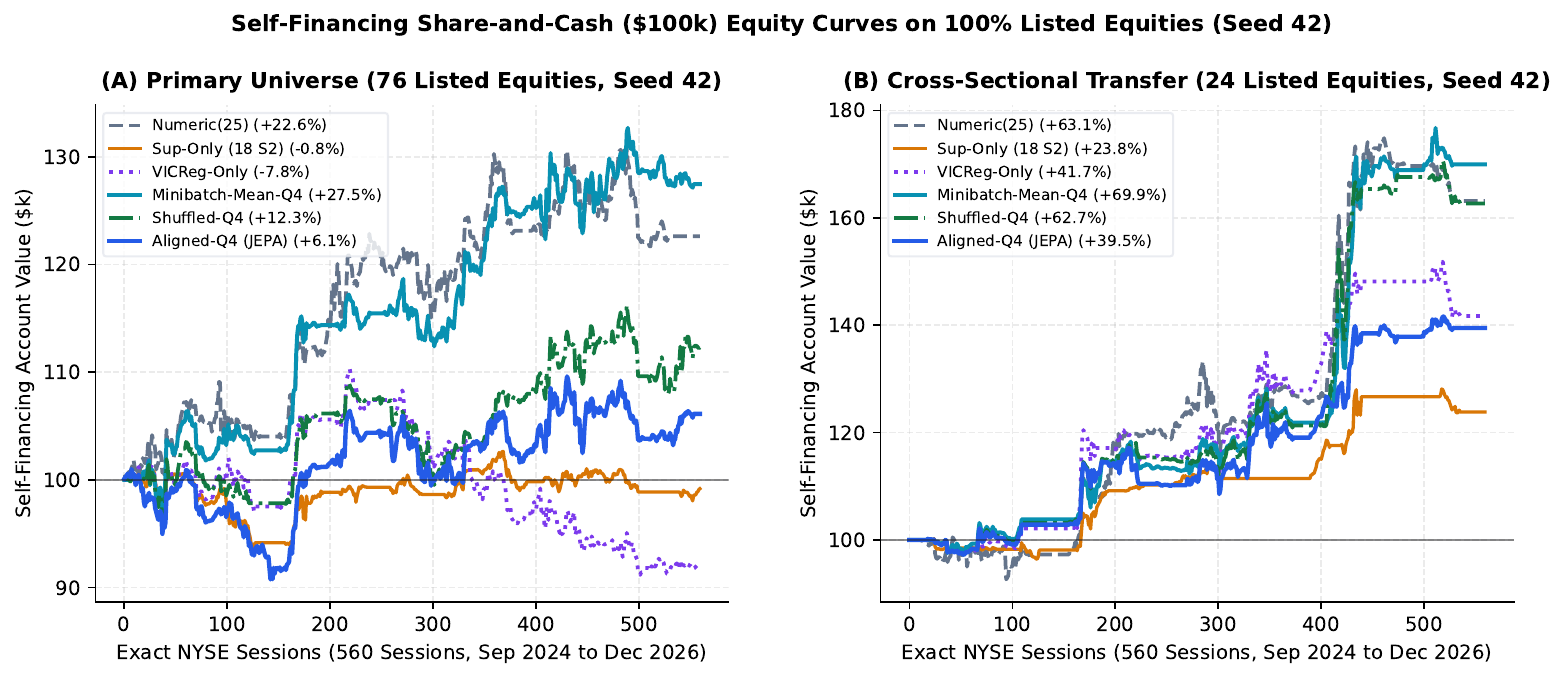}
  \caption{Clean self-financing share-and-cash (\$100k, zero daily rebalancing, 5 bps/side) equity curves across all six matched arms (seed 42) on 76 listed primary equities (left) and 24 disjoint listed transfer equities (right).}
  \label{fig:unified_eq}
\end{figure}

Three clean empirical findings follow directly from Table~\ref{tab:unified_portfolio} and Figure~\ref{fig:unified_eq}:
\begin{enumerate}
    \item \textbf{Primary 76 Listed Equities (1,629 Near-Highs):} Deterministic \texttt{Numeric(25)} achieves the highest observed self-financing return ($+22.6\%$, 252-session CAGR $+9.61\%$, Sharpe $0.88$, $\$1{,}573$ total transaction costs across $136$ fills, $+\$21.3\text{k}$ fixed-\$10k profit). \texttt{Aligned-Q4} ($+3.0\% \pm 2.9\%$, seeds $+6.1\%, +3.7\%, -0.9\%$; Sharpe $0.19 \pm 0.13$) trails \texttt{Numeric(25)} (100,000-draw 20-session block 95\% CI $[-45.96\%, +0.17\%]$, spanning zero) and trails \texttt{Shuffled-Q4} ($+10.4\% \pm 3.2\%$, seeds $+12.3\%, +5.8\%, +13.0\%$; Sharpe $0.50 \pm 0.13$; 100,000-draw 20-session CI $[-15.87\%, -0.27\%]$; block-length sensitivity $[-17.12\%, +0.93\%]$ at 10 sessions and $[-15.17\%, -1.20\%]$ at 40 sessions). \texttt{Minibatch-Mean-Q4} ($+9.8\% \pm 12.8\%$) and \texttt{VICReg-Only} ($+9.6\% \pm 12.9\%$) also rank above \texttt{Aligned-Q4}, while \texttt{Matched-Update Supervised} collapses to $53$ fills and $+1.1\% \pm 5.5\%$ (Sharpe $0.10$, cohort broad-label Brier $0.3616$ vs.\ $0.2533$ for \texttt{Numeric(25)} and $0.2500$ constant-0.50 benchmark).
    \item \textbf{Cross-Sectional Transfer on 24 Disjoint Listed Equities (477 Near-Highs, Zero Retraining):} \texttt{Numeric(25)} ($+63.1\%$, Sharpe $1.33$, $90$ fills) and \texttt{Minibatch-Mean-Q4} ($+61.3\% \pm 12.6\%$, seeds $+69.9\%, +70.5\%, +43.6\%$; Sharpe $1.65 \pm 0.19$, $+10.16\%$ mean fill, $26.4\%$ $+5\sigma$ hits) lead the panel. \texttt{Aligned-Q4} ($+37.2\% \pm 8.9\%$, seeds $+39.5\%, +46.8\%, +25.3\%$; Sharpe $1.29 \pm 0.25$) again trails \texttt{Minibatch-Mean-Q4} (100,000-draw CI $[-87.45\%, +0.46\%]$), \texttt{VICReg-Only} ($+50.5\% \pm 13.9\%$, Sharpe $1.41$), \texttt{Shuffled-Q4} ($+45.7\% \pm 17.1\%$; 100,000-draw CI $[-52.25\%, +12.93\%]$), and \texttt{Numeric(25)} (100,000-draw CI $[-118.33\%, +15.14\%]$), while ranking above \texttt{Matched-Update Supervised} ($+15.2\% \pm 7.0\%$, 18 fills; 100,000-draw 20-session CI $[-0.56\%, +59.24\%]$, spanning zero). These transfer returns mostly reflect the panel's drift rather than ranking skill. \texttt{Numeric(25)} ranks strict $+5\sigma$ hits on this panel worse than chance (AUC $0.4397$, Table~\ref{tab:redundancy_interaction}), yet random entry on the same number of near-highs already earns $+50.3\%$ on average (Table~\ref{tab:benchmarks}). Two facts reconcile the two numbers: portfolio triggers are ranked on the broad label $y_+$, which includes positive timeouts, and in a panel that rose $108.6\%$ over the sample almost any 20-session long position near a high is profitable.
    \item \textbf{Cohort Probability Quality:} Across the $1{,}629$ primary near-highs on the broad $y_+$ label, every model scores worse than a constant 50\% forecast (Brier $0.2500$): \texttt{Numeric(25)} $0.2533$, \texttt{VICReg-Only} $0.2626$, \texttt{Minibatch-Mean-Q4} $0.2620$, \texttt{Shuffled-Q4} $0.2623$, \texttt{Aligned-Q4} $0.2628$, and \texttt{Matched-Update Supervised} $0.3616$. Model outputs should therefore be interpreted strictly as ranking scores rather than calibrated breakout probabilities.
\end{enumerate}

\subsection{Passive and Random-Entry Benchmarks}
\label{sec:benchmarks}
Table~\ref{tab:benchmarks} places every arm against two benchmarks computed over the same 560 sessions with the same costs. The first is equal-weight buy-and-hold of the panel. The second is a random-entry placebo that triggers the same number of eligible near-highs as the arm, chosen uniformly at random, and replays them through the identical simulator; it isolates what the near-high filter and the slot rules earn without any model.

\begin{table}[t]
\centering
\caption{Passive and random-entry benchmarks over the same 560 NYSE sessions. Buy-and-hold invests equal dollars in every panel stock at the first-session open and holds to the last close (5 bps per side). The random-entry placebo triggers $k$ eligible near-highs drawn uniformly at random, with $k$ equal to each arm's 3-seed mean trigger count, assigns random priority, and runs the identical simulator (2,000 draws). Because arm returns are 3-seed means, they are ranked against the distribution of means of three independent placebo draws; the bracket gives its 5th and 95th percentiles.}
\label{tab:benchmarks}
\footnotesize
\setlength{\tabcolsep}{3.5pt}
\begin{tabular}{lrrrrrcr}
\toprule
\textbf{Strategy} & $k$ & \textbf{\makecell{Net\\Return}} & \textbf{Sharpe} & \textbf{\makecell{Max\\DD}} & \textbf{\makecell{Avg.\\Deployed}} & \textbf{\makecell{Random Entry,\\Same $k$}} & \textbf{\makecell{Arm\\Pctile}} \\
\midrule
\multicolumn{8}{l}{\textit{Panel A: Primary 76 listed equities}} \\
Equal-weight buy-and-hold & -- & $+30.4\%$ & 0.78 & $-20.9\%$ & 100\% & -- & -- \\
Numeric(25) & 254 & $+22.6\%$ & 0.88 & $-7.0\%$ & 46.0\% & \makecell{$+11.7\%$\\[-1pt] {\scriptsize $[+1.8, +22.0]$}} & 95.9 \\
Matched-Update Sup. & 56 & $+1.1\%$ & 0.10 & $-7.3\%$ & 17.9\% & \makecell{$+3.3\%$\\[-1pt] {\scriptsize $[-2.4, +9.2]$}} & 27.3 \\
VICReg-Only & 144 & $+9.6\%$ & 0.48 & $-10.2\%$ & 36.8\% & \makecell{$+8.7\%$\\[-1pt] {\scriptsize $[-0.3, +18.1]$}} & 57.2 \\
Minibatch-Mean-Q4 & 148 & $+9.8\%$ & 0.44 & $-8.8\%$ & 37.8\% & \makecell{$+8.9\%$\\[-1pt] {\scriptsize $[+0.4, +18.0]$}} & 58.7 \\
Shuffled-Q4 & 144 & $+10.4\%$ & 0.50 & $-8.6\%$ & 36.3\% & \makecell{$+8.8\%$\\[-1pt] {\scriptsize $[-0.2, +18.1]$}} & 62.2 \\
\textbf{Aligned-Q4 JEPA} & 142 & $+3.0\%$ & 0.19 & $-11.0\%$ & 36.5\% & \makecell{$+8.7\%$\\[-1pt] {\scriptsize $[+0.0, +17.9]$}} & 14.6 \\
Every eligible near-high & 1{,}629 & $+0.5\%$ & \multicolumn{4}{l}{\scriptsize random priority; 5--95\%: $[-11.4, +12.6]$} & -- \\
\midrule
\multicolumn{8}{l}{\textit{Panel B: Transfer 24 listed equities}} \\
Equal-weight buy-and-hold & -- & $+108.6\%$ & 0.98 & $-41.9\%$ & 100\% & -- & -- \\
Numeric(25) & 146 & $+63.1\%$ & 1.33 & $-12.7\%$ & 30.3\% & \makecell{$+50.3\%$\\[-1pt] {\scriptsize $[+33.4, +68.3]$}} & 88.2 \\
Matched-Update Sup. & 18 & $+15.2\%$ & 1.19 & $-5.0\%$ & 6.4\% & \makecell{$+8.7\%$\\[-1pt] {\scriptsize $[+2.2, +15.9]$}} & 93.5 \\
VICReg-Only & 69 & $+50.5\%$ & 1.41 & $-8.6\%$ & 19.7\% & \makecell{$+34.0\%$\\[-1pt] {\scriptsize $[+20.4, +48.7]$}} & 96.5 \\
Minibatch-Mean-Q4 & 60 & $+61.3\%$ & 1.65 & $-8.0\%$ & 17.9\% & \makecell{$+30.4\%$\\[-1pt] {\scriptsize $[+17.4, +44.4]$}} & $>$99.9 \\
Shuffled-Q4 & 64 & $+45.7\%$ & 1.23 & $-9.3\%$ & 18.7\% & \makecell{$+31.7\%$\\[-1pt] {\scriptsize $[+18.7, +45.7]$}} & 95.0 \\
\textbf{Aligned-Q4 JEPA} & 62 & $+37.2\%$ & 1.29 & $-7.8\%$ & 18.4\% & \makecell{$+31.0\%$\\[-1pt] {\scriptsize $[+18.3, +44.7]$}} & 78.5 \\
Every eligible near-high & 477 & $+82.8\%$ & \multicolumn{4}{l}{\scriptsize random priority; 5--95\%: $[+58.3, +108.7]$} & -- \\
\bottomrule
\end{tabular}
\end{table}

No arm beats buy-and-hold on total return in either panel: $+30.4\%$ on the primary panel and $+108.6\%$ on the transfer panel. Because the slot rules keep the account between $6\%$ and $46\%$ invested on average, the arms carry far smaller drawdowns ($-5.0\%$ to $-12.7\%$ against $-20.9\%$ and $-41.9\%$), and several post higher Sharpe ratios than buy-and-hold. Against random entry, \texttt{Numeric(25)} sits at the 95.9th percentile on the primary panel, while \texttt{Aligned-Q4} sits at the 14.6th percentile, below random selection of the same number of near-highs. The three non-aligned pretrained arms fall between the 57th and 63rd percentiles. On the transfer panel, \texttt{Minibatch-Mean-Q4} exceeds every placebo mean of three draws, and \texttt{VICReg-Only} and \texttt{Shuffled-Q4} reach the 95th to 97th percentiles, but \texttt{Aligned-Q4} again ranks lowest among the pretrained arms (78.5th percentile). Trading every eligible near-high with random priority earns $+0.5\%$ on the primary panel and $+82.8\%$ on the transfer panel, which confirms that the near-high filter itself carries no edge in the primary universe.

\paragraph{Multiple Testing.} The two panels contain 16 distinct strategies each (five pretrained or supervised arms across three seeds plus the deterministic \texttt{Numeric(25)}). Deflating Sharpe ratios for this number of trials~\cite{bailey2014deflated} raises the annualized Sharpe ratio expected from the best of 16 skill-less trials to $0.83$ on the primary panel and $0.55$ on the transfer panel, given the observed dispersion of trial Sharpe ratios. On the primary panel the best single trial (\texttt{Minibatch-Mean-Q4}, seed 42, Sharpe $1.14$) has a deflated Sharpe ratio of $0.68$, and \texttt{Numeric(25)} has $0.53$; neither clears a conventional $0.95$ threshold. On the transfer panel the best trial (\texttt{Minibatch-Mean-Q4}, seed 102, Sharpe $1.87$) has a deflated Sharpe ratio of $0.99$. That test is against zero excess return, not against buy-and-hold, and the panel's drift accounts for much of it.

\section{Mechanism Analysis: Expected-Gradient Identity, Real-Data Redundancy Test, and Planted-Signal Sensitivity}
\label{sec:mechanism}

\subsection{Expected-Gradient Identity for Minibatch Target Shuffling}
Under squared-error prediction loss and a uniform random permutation $\pi$ over a minibatch of size $B$ with context predictions $\{p_i\}_{i=1}^B$, stopped-gradient target embeddings $\{z_j\}_{j=1}^B$, and unnormalized minibatch mean $m = \frac{1}{B}\sum_{j=1}^B z_j$, expanding the expectation over $\pi$ yields the exact conditional identity:
\begin{equation}
  \mathbb{E}_{\pi}\!\left[\frac{1}{B}\sum_{i=1}^{B} \|p_i - z_{\pi(i)}\|_2^2\right]
  = \frac{1}{B}\sum_{i=1}^{B} \|p_i - m\|_2^2 + \frac{1}{B}\sum_{j=1}^{B} \|z_j - m\|_2^2.
  \label{eq:shuffled_mean_identity}
\end{equation}
Because the second term is independent of $p_i$, the expected predictor gradient of \texttt{Shuffled-Q4} for a fixed minibatch equals the deterministic gradient of predicting the unnormalized centroid $m$ (\texttt{Minibatch-Mean-Q4}), plus zero-mean permutation noise. Table~\ref{tab:unified_portfolio} confirms this decomposition directly on clean listed equities: removing permutation noise (\texttt{Minibatch-Mean-Q4}) matches \texttt{Shuffled-Q4} on primary equities ($+9.8\%$ vs.\ $+10.4\%$) and achieves the highest Sharpe ratio ($1.65$) and highest mean fill return ($+10.16\%$) of any model on the 24-stock transfer panel, while \texttt{VICReg-Only} achieves $+9.6\%$ primary and $+50.5\%$ transfer with zero prediction loss.

\subsection{What the Aligned Predictor Learns: Information Content of Q4}
\label{sec:q4info}
With dealer gamma set to zero, the Q4 renderer draws the potential-well map from three inputs: dimensionless price $\tilde{p}_\tau$, signed flow $f_\tau$, and Amihud stiffness $\kappa_\tau$. The first two also enter Q1, so a natural concern is that Q4 is nearly empty or merely restates Q1--Q3. Three measurements on the $18{,}189$ primary windows rule this out and locate the problem elsewhere.

First, Q4 is the most variable quadrant in pixel space: its mean per-pixel variance is $0.0164$, against $0.0033$, $0.0082$, and $0.0087$ for Q1, Q2, and Q3. Second, Q4 is largely not linearly recoverable from Q1--Q3: a ridge regression on 64 principal components of the Q1--Q3 pixels, fitted on each fold's embargoed training windows, explains only $11.2\%$, $11.5\%$, and $11.9\%$ of held-out Q4 pixel variance in Folds 1--3. Third, Q4 carries little label information on its own: linear probes (PCA-12 plus logistic, $C = 0.05$) on strict $+5\sigma$ \texttt{upper\_first} hits across the $1{,}629$ out-of-sample near-highs reach a pooled ROC-AUC of $0.518$ from Q4 pixels alone (date-cluster bootstrap 95\% CI $[0.469, 0.563]$), $0.536$ from Q1--Q3 pixels ($[0.485, 0.583]$), and $0.509$ from the full glyph ($[0.452, 0.560]$).

The embedding-level controls in Table~\ref{tab:q4_controls} explain why pairing then adds nothing. The EMA target embeddings of Q4 are tightly concentrated around their mean (norm $0.9613$ on the unit sphere; held-out variance $0.001179$ per dimension), and the learned predictor's held-out error ($0.001198$) is $1.26\%$ \emph{higher} than that of the constant training-mean target ($0.001183$), while beating a predictor fed shuffled context by only $3.04\%$. On held-out data, therefore, the aligned objective delivers no example-specific information beyond the target centroid, which is exactly what \texttt{Minibatch-Mean-Q4} optimizes by construction (Equation~\ref{eq:shuffled_mean_identity}). Q4 pixels vary substantially from window to window, but that variation reaches the target embedding only weakly and is not label-relevant at the linear-probe level.

\subsection{Direct \texorpdfstring{$2\times 4$}{2x4} Real-Data Numerical-Redundancy Interaction Test}
To test whether numerical redundancy explains the lack of an alignment gain on real listed equities, we cross all four Stage-1 pretraining arms (\texttt{VICReg-Only}, \texttt{Minibatch-Mean-Q4}, \texttt{Shuffled-Q4}, \texttt{Aligned-Q4}) with downstream linear heads receiving either \textbf{zero numerical features} (\texttt{Vis-Only}, PCA-12 of frozen Stage-1 embeddings) or \textbf{all 25 numerical features} (\texttt{Vis+Num(25)}). Our prespecified primary representation endpoint is held-out ROC-AUC (with Brier secondary) on \textbf{strict $+5\sigma$ \texttt{upper\_first} hits} (timeouts $= 0$). We estimate the interaction $\Delta_{\mathrm{int}} = (\text{AUC}_{\text{Aligned}} - \text{AUC}_{\text{Shuffled}})_{\text{Vis+Num25}} - (\text{AUC}_{\text{Aligned}} - \text{AUC}_{\text{Shuffled}})_{\text{VisOnly}}$ for each seed using 1,000 paired calendar-date cluster bootstrap draws.

\begin{table}[t]
\centering
\caption{Direct Real-Data Numerical-Redundancy Interaction Test on Frozen Stage-1 Checkpoints (3-Seed Mean $\pm$ Std, Strict $+5\sigma$ \texttt{upper\_first} Hits, Timeouts $= 0$). Primary 76 listed equities ($n = 1,629$, \texttt{Numeric(25)} AUC $= 0.5642$, Brier $= 0.1474$, train-prevalence Brier $= 0.1482$, constant-$0.5$ Brier $= 0.2500$); Transfer 24 listed equities ($n = 477$, \texttt{Numeric(25)} AUC $= 0.4397$, Brier $= 0.2070$). Supervised-only has no Stage-1 encoder (omitted from frozen Stage-1 table).}
\label{tab:redundancy_interaction}
\small
\setlength{\tabcolsep}{4pt}
\begin{tabular}{lcccc}
\toprule
\textbf{Frozen Stage-1 Arm} & \textbf{\makecell{Vis-Only\\AUC}} & \textbf{\makecell{Vis-Only\\Brier $\downarrow$}} & \textbf{\makecell{Vis+Num(25)\\AUC}} & \textbf{\makecell{Vis+Num(25)\\Brier $\downarrow$}} \\
\midrule
\multicolumn{5}{l}{\textit{Panel A: Primary 76 Listed Equities}} \\
VICReg-Only Stage 1 & 0.5082 $\pm$ 0.0155 & 0.1481 $\pm$ 0.0007 & 0.5652 $\pm$ 0.0052 & 0.1475 $\pm$ 0.0004 \\
Minibatch-Mean-Q4 & 0.5016 $\pm$ 0.0089 & 0.1479 $\pm$ 0.0004 & 0.5628 $\pm$ 0.0035 & 0.1476 $\pm$ 0.0003 \\
Shuffled-Q4 & 0.4895 $\pm$ 0.0062 & 0.1482 $\pm$ 0.0002 & 0.5569 $\pm$ 0.0048 & 0.1478 $\pm$ 0.0001 \\
\textbf{Aligned-Q4 (JEPA)} & 0.4801 $\pm$ 0.0040 & 0.1485 $\pm$ 0.0002 & 0.5560 $\pm$ 0.0035 & 0.1479 $\pm$ 0.0001 \\
\textit{Aligned $-$ Shuffled} & $-0.0094$ & -- & $-0.0008$ & $\Delta_{\mathrm{int}} = +0.0086$ \\
\midrule
\multicolumn{5}{l}{\textit{Panel B: Transfer 24 Listed Equities}} \\
VICReg-Only Stage 1 & 0.4895 $\pm$ 0.0376 & 0.1930 $\pm$ 0.0012 & 0.4475 $\pm$ 0.0049 & 0.2068 $\pm$ 0.0009 \\
Minibatch-Mean-Q4 & 0.4994 $\pm$ 0.0245 & 0.1928 $\pm$ 0.0009 & 0.4509 $\pm$ 0.0040 & 0.2065 $\pm$ 0.0008 \\
Shuffled-Q4 & 0.4927 $\pm$ 0.0371 & 0.1932 $\pm$ 0.0016 & 0.4476 $\pm$ 0.0091 & 0.2068 $\pm$ 0.0011 \\
\textbf{Aligned-Q4 (JEPA)} & 0.4746 $\pm$ 0.0191 & 0.1934 $\pm$ 0.0012 & 0.4473 $\pm$ 0.0108 & 0.2069 $\pm$ 0.0015 \\
\textit{Aligned $-$ Shuffled} & $-0.0181$ & -- & $-0.0004$ & $\Delta_{\mathrm{int}} = +0.0178$ \\
\bottomrule
\end{tabular}
\end{table}

Table~\ref{tab:redundancy_interaction} provides a direct test of the numerical-redundancy hypothesis on real listed equities:
\begin{itemize}
    \item \textbf{Even with zero numerical features (\texttt{Vis-Only}), \texttt{Aligned-Q4} does not beat \texttt{Shuffled-Q4}, \texttt{Minibatch-Mean-Q4}, or \texttt{VICReg-Only}.} On Primary 76, Visual-Only AUC is $0.4801 \pm 0.0040$ for \texttt{Aligned-Q4} versus $0.4895 \pm 0.0062$ for \texttt{Shuffled-Q4} ($\Delta = -0.0094$; seedwise $-0.0123, -0.0092, -0.0069$), $0.5016 \pm 0.0089$ for \texttt{Minibatch-Mean-Q4}, and $0.5082 \pm 0.0155$ for \texttt{VICReg-Only}. On Transfer 24, Visual-Only AUC is $0.4746$ for \texttt{Aligned-Q4} versus $0.4927$ for \texttt{Shuffled-Q4} and $0.4994$ for \texttt{Minibatch-Mean-Q4}.
    \item \textbf{Adding \texttt{Numeric(25)} leaves the interaction unresolved.} On Primary 76, all three seedwise interaction estimates span zero: Seed 42 $+0.0121$ $[-0.0153, +0.0396]$, Seed 102 $+0.0112$ $[-0.0116, +0.0339]$, Seed 202 $+0.0024$ $[-0.0196, +0.0248]$ (mean $\Delta_{\mathrm{int}} = +0.0086$). On Transfer 24, seedwise interactions are $+0.0189$ $[-0.0258, +0.0661]$, $-0.0180$ $[-0.0563, +0.0173]$, and $+0.0524$ $[-0.0001, +0.0996]$ (mean $+0.0178$). Across the two listed-equity panels, preserving example-level Q4 pairing produced no detectable improvement in strict upper-barrier prediction under the tested encoder and probe protocol.
\end{itemize}

\subsection{Matched Q1--Q3 Inference Mask and External 30-ADR Panel}
Because Table~\ref{tab:redundancy_interaction} encoded full four-quadrant glyphs at inference whereas the synthetic probe masks Q4, we pre-registered a matched \textbf{Q1--Q3-only (masked Q4)} protocol (SHA-256 fingerprint in the Data and Code Availability statement; minimum effect of interest $\delta_{\min} = +0.020$ ROC-AUC; contiguous 20-session joint moving-block bootstrap across 2,000 shared draws over all arms, heads, and all three seeds) prior to downloading an independently sourced external panel of \textbf{30 non-U.S.\ global ADRs} from Yahoo Finance (\texttt{ASML, NVO, TM, SONY, SHEL, BP, HSBC, UL, DEO, GSK, AZN, SNY, BTI, RIO, BHP, VALE, RY, TD, BNS, BMO, SHOP, SPOT, SE, MELI, NU, TSM, INFY, HDB, SAP, UBS}; zero overlap with the 100 U.S.\ equities; $n = 647$ OOS near-highs settling through 2026-12-08). The hypothesis of interest is one-sided: an alignment gain of at least $\delta_{\min}$. We reject it when the upper limit of the two-sided 95\% bootstrap interval falls below $\delta_{\min}$, which is a one-sided non-superiority test at the 2.5\% level~\cite{schuirmann1987comparison}. The frozen protocol file labels $\delta_{\min}$ an equivalence margin; because only the upper bound is tested, we use the narrower term here.

\begin{table}[t]
\centering
\caption{Matched Q1--Q3 Inference Mask (Q4 Masked, Identical to Synthetic Probe) Frozen Stage-1 Strict $+5\sigma$ \texttt{upper\_first} ROC-AUC Across Three Panels (3-Seed Mean $\pm$ Std; Contiguous 20-Session Joint Block-Bootstrap 95\% CIs, 2,000 Shared Draws; Pre-Registered Non-Superiority Margin $\delta_{\min} = +0.020$ ROC-AUC).}
\label{tab:matched_mask_3panels}
\footnotesize
\setlength{\tabcolsep}{3pt}
\resizebox{\linewidth}{!}{%
\begin{tabular}{lccccc}
\toprule
\textbf{Panel / Arm} & \textbf{\makecell{Vis-Only\\AUC}} & \textbf{\makecell{Vis+Num(25)\\AUC}} & \textbf{\makecell{Aligned$-$Shuffled\\(Vis-Only)}} & \textbf{\makecell{Aligned$-$Shuffled\\(Vis+Num)}} & \textbf{$\Delta_{\mathrm{int}}$} \\
\midrule
\multicolumn{6}{l}{\textit{Primary 76 ($n = 1{,}629$, hits $= 289$, Numeric(25) AUC $= 0.5642$)}} \\
VICReg-Only Stage 1 & 0.4973 $\pm$ 0.0075 & 0.5644 $\pm$ 0.0052 & & & \\
Minibatch-Mean-Q4 & 0.4923 $\pm$ 0.0078 & 0.5599 $\pm$ 0.0015 & & & \\
Shuffled-Q4 & 0.4951 $\pm$ 0.0178 & 0.5608 $\pm$ 0.0062 & & & \\
\textbf{Aligned-Q4 (JEPA)} & 0.4773 $\pm$ 0.0052 & 0.5585 $\pm$ 0.0048 & \makecell{$-0.0177$\\ {\scriptsize $[-0.0436, -0.0083]$}} & \makecell{$-0.0023$\\ {\scriptsize $[-0.0189, +0.0012]$}} & \makecell{$+0.0154$\\ {\scriptsize $[+0.0039, +0.0330]$}} \\
\midrule
\multicolumn{6}{l}{\textit{Transfer 24 ($n = 477$, hits $= 122$, Numeric(25) AUC $= 0.4397$)}} \\
VICReg-Only Stage 1 & 0.5196 $\pm$ 0.0204 & 0.4582 $\pm$ 0.0016 & & & \\
Minibatch-Mean-Q4 & 0.4785 $\pm$ 0.0161 & 0.4539 $\pm$ 0.0079 & & & \\
Shuffled-Q4 & 0.4956 $\pm$ 0.0373 & 0.4532 $\pm$ 0.0126 & & & \\
\textbf{Aligned-Q4 (JEPA)} & 0.4963 $\pm$ 0.0129 & 0.4570 $\pm$ 0.0023 & \makecell{$+0.0007$\\ {\scriptsize $[-0.0272, +0.0204]$}} & \makecell{$+0.0039$\\ {\scriptsize $[-0.0022, +0.0072]$}} & \makecell{$+0.0031$\\ {\scriptsize $[-0.0147, +0.0272]$}} \\
\midrule
\multicolumn{6}{l}{\textit{External 30 non-U.S.\ ADRs ($n = 647$, hits $= 145$, Numeric(25) AUC $= 0.5402$)}} \\
VICReg-Only Stage 1 & 0.4820 $\pm$ 0.0344 & 0.5355 $\pm$ 0.0092 & & & \\
Minibatch-Mean-Q4 & 0.4715 $\pm$ 0.0163 & 0.5409 $\pm$ 0.0071 & & & \\
Shuffled-Q4 & 0.4737 $\pm$ 0.0176 & 0.5397 $\pm$ 0.0046 & & & \\
\textbf{Aligned-Q4 (JEPA)} & 0.4817 $\pm$ 0.0190 & 0.5400 $\pm$ 0.0088 & \makecell{$+0.0080$\\ {\scriptsize $[-0.0305, +0.0479]$}} & \makecell{$+0.0003$\\ {\scriptsize $[-0.0068, +0.0055]$}} & \makecell{$-0.0077$\\ {\scriptsize $[-0.0462, +0.0282]$}} \\
\bottomrule
\end{tabular}%
}
\end{table}

Table~\ref{tab:matched_mask_3panels} confirms that masking Q4 at inference does not uncover a hidden alignment benefit. Under \texttt{Vis+Num(25)}, the upper 95\% joint contiguous-block confidence limit for both \texttt{Aligned} minus \texttt{Shuffled} and \texttt{Aligned} minus \texttt{Minibatch-Mean} strictly excludes the pre-registered $+0.020$ ROC-AUC margin on \textbf{all three panels}: Primary 76 ($-0.0023$ $[-0.0189, +0.0012]$ vs.\ shuffled; $-0.0014$ $[-0.0179, +0.0019]$ vs.\ centroid), Transfer 24 ($+0.0039$ $[-0.0022, +0.0072]$; $+0.0032$ $[-0.0116, +0.0115]$), and External 30 Global ADRs ($+0.0003$ $[-0.0068, +0.0055]$; $-0.0008$ $[-0.0131, +0.0070]$). On Primary 76, Visual-Only (Q1--Q3) also strictly excludes $+0.020$ ($-0.0177$ $[-0.0436, -0.0083]$ vs.\ shuffled; $-0.0150$ $[-0.0445, -0.0077]$ vs.\ centroid). Both of these intervals also exclude zero from below, so in this cell alignment is significantly \emph{worse} than either control rather than merely no better, while Visual-Only intervals on the smaller Transfer 24 ($n = 477$) and External 30-ADR ($n = 647$) panels remain wider and span zero ($+0.0007$ $[-0.0272, +0.0204]$ and $+0.0080$ $[-0.0305, +0.0479]$).

\subsection{Dual-Regime Planted-Signal Sensitivity Test (Independent Replications)}
To verify that the negative result on real daily equities is not an artifact of encoder incapability or loss weighting, we construct $64\times 64\times 3$ synthetic two-view glyphs with independent latent factors $u, v \sim \mathcal{N}(0, 1)$ plus $16$ spatial Gaussian nuisances: Q1--Q3 encode $(u, v)$ and all $16$ nuisances, while Q4 encodes strictly $u$ plus independent pixel noise. Using \textbf{$N = 8$ completely independent dataset-and-encoder replications} (one fresh unlabeled dataset, probe split $n = 64$, test set $n = 1{,}200$, and paired encoder seed per replication; 95\% $t$-CIs with $\text{df} = 7$), we evaluate \texttt{Aligned-Q4} minus \texttt{Shuffled-Q4} across numerical side-channel correlation $\rho = \text{Corr}(s, u) \in \{0.0, 0.25, 0.50, 0.75, 0.95\}$ under \textbf{both} a high prediction weight ($25.0$ pred / $0.10$ VICReg) and the \textbf{exact financial loss weight} ($1.0$ pred / $0.50$ VICReg).

\begin{figure}[t]
  \centering
  \includegraphics[width=\textwidth]{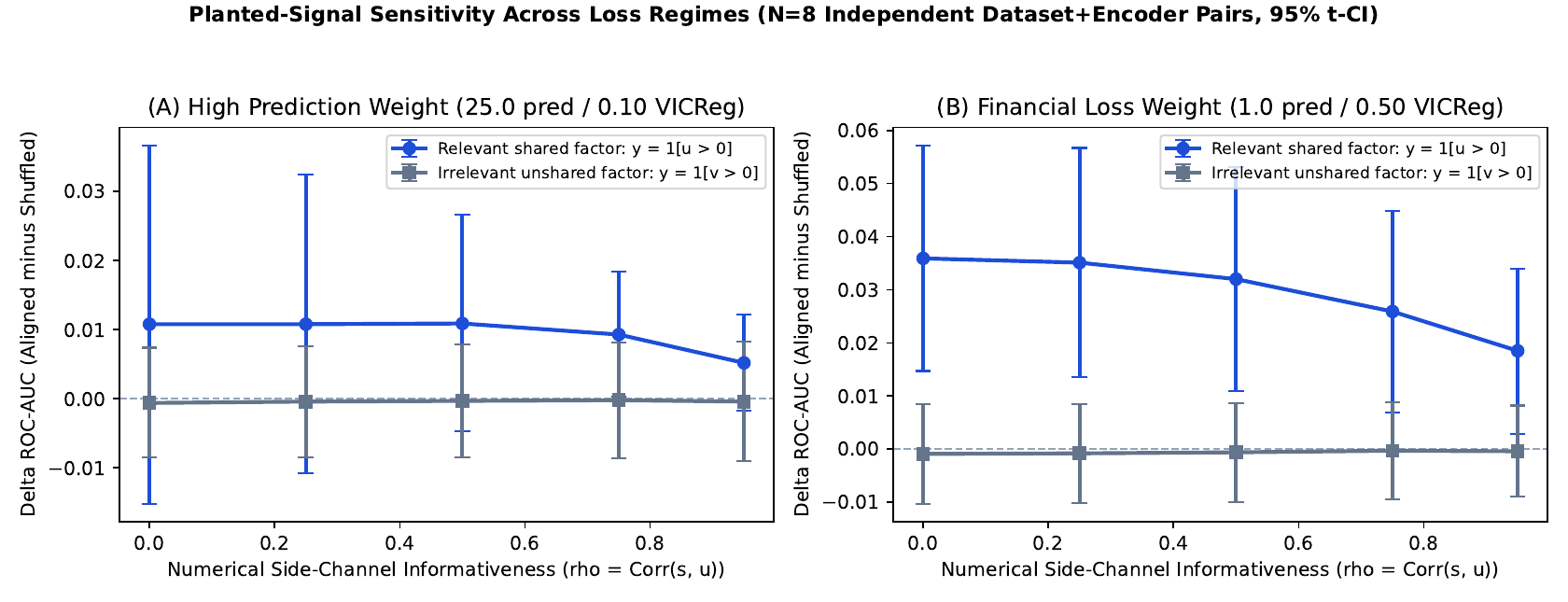}
  \caption{Controlled two-view planted-signal sensitivity across $N = 8$ independent dataset-and-encoder pairs (95\% $t$-CIs, $\text{df} = 7$). Under the exact financial loss weight ($1.0$ pred / $0.50$ VICReg, Panel B), \texttt{Aligned-Q4} beats \texttt{Shuffled-Q4} on the relevant shared factor $y = \mathbb{1}[u > 0]$ by $+0.0359$ $[+0.0147, +0.0572]$ at $\rho = 0$ and decays monotonically to $+0.0185$ $[+0.0029, +0.0340]$ at $\rho = 0.95$, while remaining flat at zero ($-0.0009$ to $-0.0003$) on the unshared factor $y = \mathbb{1}[v > 0]$.}
  \label{fig:planted_interaction}
\end{figure}

Figure~\ref{fig:planted_interaction} shows that under the exact financial loss weights ($1.0 / 0.50$, Panel B), \texttt{Aligned-Q4} beats \texttt{Shuffled-Q4} on the relevant shared factor $y = \mathbb{1}[u > 0]$ across all $\rho$ ($+0.0359$ $[+0.0147, +0.0572]$ and $+0.0234$ Brier reduction at $\rho = 0$, decaying monotonically to $+0.0185$ $[+0.0029, +0.0340]$ at $\rho = 0.95$), with positive within-pair attenuation from $\rho = 0$ to $\rho = 0.95$ in \textbf{all eight independent replications} (mean attenuation $+0.0174$ ROC-AUC, 95\% $t$-CI $[+0.0085, +0.0264]$), while remaining flat near zero ($-0.0009$ to $-0.0003$) on the unshared factor $y = \mathbb{1}[v > 0]$. Under the high prediction weight ($25.0 / 0.10$, Panel A), the direction matches ($+0.0108$ decaying to $+0.0052$; within-pair attenuation $+0.0055$ $[-0.0219, +0.0329]$, 6/8 positive; unshared $-0.0006$ to $-0.0002$) with wider encoder-level variance. This positive control establishes that the learning procedure can detect a planted shared factor under the specified financial objective, without determining whether an alternative representation could extract additional signal from real market Q4 contours.

\section{Limitations and Conclusion}
Five limitations bound this study. (i) The 24-equity transfer panel tests cross-sectional generalization over shared market dates rather than a later post-freeze calendar period, which remains under prospective tracking in an append-only SHA-256 hash-chained shadow ledger. (ii) Historical dealer net gamma is set identically to zero in offline daily backtests because point-in-time options surface history is unavailable, leaving open whether live intraday gamma contours supply a label-relevant shared factor $u$ in the sense of Figure~\ref{fig:planted_interaction}. (iii) The evaluation spans one 560-session period in which both panels rose; Table~\ref{tab:benchmarks} shows that panel drift, not model skill, accounts for most transfer-panel profit. (iv) Three seeds per arm give limited power for between-arm portfolio comparisons, which is why the main inferences rest on the pre-registered representation test and the random-entry benchmarks rather than on return differences alone. (v) The random-entry placebo draws triggers uniformly across folds, whereas model triggers follow each fold's causal threshold, so the placebo matches trade count but not the fold distribution of trades.

\begin{sloppypar}
In conclusion, rebuilding the entire evaluation on 100 strictly exchange-listed NYSE/NASDAQ equities (zero modeled or pre-IPO series) with a self-financing share-and-cash portfolio simulator and shared checkpoints yields a clear, auditable empirical contrast: \texttt{Numeric(25)} leads the arms on primary equities ($+22.6\%$, above 95.9\% of random-entry outcomes but below equal-weight buy-and-hold at $+30.4\%$), while the mean-target and VICReg-only arms both achieved higher mean portfolio returns than the aligned arm on both panels (\texttt{Minibatch-Mean-Q4} $+9.8\%$ primary, $+61.3\%$ and Sharpe $1.65$ transfer; \texttt{VICReg-Only} $+9.6\%$ primary, $+50.5\%$ transfer; \texttt{Aligned-Q4} $+3.0\%$ primary, $+37.2\%$ transfer; \texttt{Matched-Update Supervised} $+1.1\%$ primary, $+15.2\%$ transfer). Under a pre-registered matched Q1--Q3 inference mask (Q4 masked, identical to the synthetic probe), joint contiguous 20-session block-bootstrap intervals on \texttt{Vis+Num(25)} strictly exclude a $+0.020$ ROC-AUC alignment gain across Primary 76 ($[-0.0189, +0.0012]$), Transfer 24 ($[-0.0022, +0.0072]$), and an independently sourced external panel of 30 non-U.S.\ global ADRs ($[-0.0068, +0.0055]$ vs.\ shuffled; $[-0.0131, +0.0070]$ vs.\ centroid). In the controlled simulation across eight independent replications under the financial loss weights, the mean alignment advantage decreased monotonically with numerical redundancy and was smaller at $\rho = 0.95$ than at $\rho = 0$ in all eight replications (mean paired decrease $0.0174$ ROC-AUC, 95\% $t$-CI $[0.0085, 0.0264]$). On real data the aligned predictor does not improve on the target centroid, which explains why aligned, shuffled, and minibatch-mean pretraining behave alike.
\end{sloppypar}

\section*{Data and Code Availability}
Code, ledgers, and results are publicly available at \url{https://github.com/mohankreddy/quadglyph-jepa}. The replication package contains the per-security universe audit, the manifest of all $9{,}098$ out-of-sample decisions, per-seed executed-fill ledgers and daily NAV series, the 100,000-draw portfolio intervals, the passive and random-entry benchmarks, the Q4 information diagnostics and clean-checkpoint controls, the deflated Sharpe calculations, the external ADR audit, row-level frozen-probe predictions, and the planted-signal results. Code: \path{run_clean_unified_study.py} (portfolio replay and $2\times4$ interaction test), \path{run_matched_mask_and_external_panel.py} (pre-registered Q1--Q3 protocol), \path{run_planted_signal_exp2.py} (positive control), \path{run_passive_and_placebo_benchmarks.py} (Table~\ref{tab:benchmarks}), \path{run_q4_information_and_clean_controls.py} (Table~\ref{tab:q4_controls}, Figure~\ref{fig:vicreg_rankme}, Section~\ref{sec:q4info}), and \path{quadglyph_portfolio_intervals.py}. The pre-registered protocol (\path{frozen_ml_protocol.json}) carries the SHA-256 fingerprint \path{bb604e7e64c031f9630a18298eda3df22b57b353c08bde134acd2e609b2dc0b8}, which is also recorded in the matched-mask results file.

\bibliographystyle{plain}
\bibliography{references}

\begin{thebibliography}{10}

\bibitem{amihud2002illiquidity}
Yakov Amihud.
\newblock Illiquidity and stock returns: Cross-section and time-series effects.
\newblock {\em Journal of Financial Markets}, 5(1):31--56, 2002.

\bibitem{assran2023ijepa}
Mahmoud Assran, Quentin Duval, Ishan Misra, Piotr Bojanowski, Pascal Vincent,
  Michael Rabbat, Yann LeCun, and Nicolas Ballas.
\newblock Self-supervised learning from images with a joint-embedding
  predictive architecture.
\newblock In {\em Proceedings of the IEEE/CVF Conference on Computer Vision and
  Pattern Recognition (CVPR)}, pages 15619--15629, 2023.

\bibitem{bailey2014deflated}
David~H. Bailey and Marcos L{\'o}pez~de Prado.
\newblock The deflated sharpe ratio: Correcting for selection bias, backtest
  overfitting, and non-normality.
\newblock {\em The Journal of Portfolio Management}, 40(5):94--107, 2014.

\bibitem{bardes2022vicreg}
Adrien Bardes, Jean Ponce, and Yann LeCun.
\newblock {VICReg}: Variance-invariance-covariance regularization for
  self-supervised learning.
\newblock In {\em International Conference on Learning Representations (ICLR)},
  2022.

\bibitem{brock1992simple}
William Brock, Josef Lakonishok, and Blake LeBaron.
\newblock Simple technical trading rules and the stochastic properties of stock
  returns.
\newblock {\em The Journal of Finance}, 47(5):1731--1764, 1992.

\bibitem{chevyrev2016primer}
Ilya Chevyrev and Andrey Kormilitzin.
\newblock A primer on the signature method in machine learning.
\newblock {\em arXiv preprint arXiv:1603.03788}, 2016.

\bibitem{garrido2023rankme}
Quentin Garrido, Randall Balestriero, Laurent Najman, and Yann LeCun.
\newblock {RankMe}: Assessing the downstream performance of pretrained
  self-supervised representations by their rank.
\newblock In {\em International Conference on Machine Learning (ICML)}, volume
  202 of {\em Proceedings of Machine Learning Research}, pages 10929--10974,
  2023.

\bibitem{gu2020empirical}
Shihao Gu, Bryan Kelly, and Dacheng Xiu.
\newblock Empirical asset pricing via machine learning.
\newblock {\em The Review of Financial Studies}, 33(5):2223--2273, 2020.

\bibitem{harvey2016cross}
Campbell~R. Harvey, Yan Liu, and Heqing Zhu.
\newblock \ldots and the cross-section of expected returns.
\newblock {\em The Review of Financial Studies}, 29(1):5--68, 2016.

\bibitem{hilbert1891ueber}
David Hilbert.
\newblock {\"U}ber die stetige abbildung einer linie auf ein
  fl{\"a}chenst{\"u}ck.
\newblock {\em Mathematische Annalen}, 38(3):459--460, 1891.

\bibitem{jiang2023reimagining}
Jingwen Jiang, Bryan Kelly, and Dacheng Xiu.
\newblock (re-)imag(in)ing price trends.
\newblock {\em The Journal of Finance}, 78(6):3193--3249, 2023.

\bibitem{kunsch1989jackknife}
Hans~R. K{\"u}nsch.
\newblock The jackknife and the bootstrap for general stationary observations.
\newblock {\em The Annals of Statistics}, 17(3):1217--1241, 1989.

\bibitem{lo2000foundations}
Andrew~W. Lo, Harry Mamaysky, and Jiang Wang.
\newblock Foundations of technical analysis: Computational algorithms,
  statistical inference, and empirical implementation.
\newblock {\em The Journal of Finance}, 55(4):1705--1765, 2000.

\bibitem{lopezdeprado2018advances}
Marcos L{\'o}pez~de Prado.
\newblock {\em Advances in Financial Machine Learning}.
\newblock John Wiley \& Sons, 2018.

\bibitem{luo2026stockjepa}
Yizhi Luo, Jiahe Yi, Jianhui Zhang, and Shuo Sun.
\newblock {STOCK-JEPA}: Prior-anchored latent revision representation learning
  in equity markets.
\newblock arXiv preprint arXiv:2610.07006, 2026.

\bibitem{mahns2026finjepa}
Simon Mahns, Randall Balestriero, and Mahmoud Assran.
\newblock Joint-embedding predictive learning of latent market states in {U.S.}
  equities.
\newblock In {\em Proceedings of the 43rd International Conference on Machine
  Learning (ICML)}, Proceedings of Machine Learning Research, 2026.

\bibitem{merchant2026worldmodeling}
Humzah Merchant, Alec Guthrie, Simon Mahns, Randall Balestriero, and Bradford
  Levy.
\newblock Towards financial world modeling.
\newblock In {\em Advances in Neural Information Processing Systems (NeurIPS)},
  2026.
\newblock arXiv:2610.09048.

\bibitem{politis1994stationary}
Dimitris~N. Politis and Joseph~P. Romano.
\newblock The stationary bootstrap.
\newblock {\em Journal of the American Statistical Association},
  89(428):1303--1313, 1994.

\bibitem{schuirmann1987comparison}
Donald~J. Schuirmann.
\newblock A comparison of the two one-sided tests procedure and the power
  approach for assessing the equivalence of average bioavailability.
\newblock {\em Journal of Pharmacokinetics and Biopharmaceutics},
  15(6):657--680, 1987.

\bibitem{tolstikhin2021mlpmixer}
Ilya Tolstikhin, Neil Houlsby, Alexander Kolesnikov, Lucas Beyer, Xiaohua Zhai,
  Thomas Unterthiner, Jessica Yung, Andreas Steiner, Daniel Keysers, Jakob
  Uszkoreit, Mario Lucic, and Alexey Dosovitskiy.
\newblock {MLP-Mixer}: An all-mlp architecture for vision.
\newblock In {\em Advances in Neural Information Processing Systems (NeurIPS)},
  volume~34, pages 24261--24272, 2021.

\bibitem{wang2026finjepa}
Yihan Wang.
\newblock {Fin-JEPA}: Joint-embedding predictive representation learning for
  financial time series.
\newblock SSRN Working Paper 6855118, 2026.
\newblock \url{https://ssrn.com/abstract=6855118}.

\bibitem{wang2026mcjepa}
Yuqi Wang, Fengyuan Liu, Mukai Li, Haochen Luo, Lei Li, and Qi~Liu.
\newblock Market-conditioned {JEPA}: Learning from unpredictable market shocks.
\newblock arXiv preprint arXiv:2611.13572, 2026.

\bibitem{yang2000drift}
Dennis Yang and Qiang Zhang.
\newblock Drift-independent volatility estimation based on high, low, open, and
  close prices.
\newblock {\em The Journal of Business}, 73(3):477--492, 2000.

\end{thebibliography}

\clearpage
\appendix
\section{Production Pure-NumPy CPU Runtime and Visual Atlas}
\label{sec:inference}
\begin{figure}[t]
  \centering
  \includegraphics[width=\textwidth]{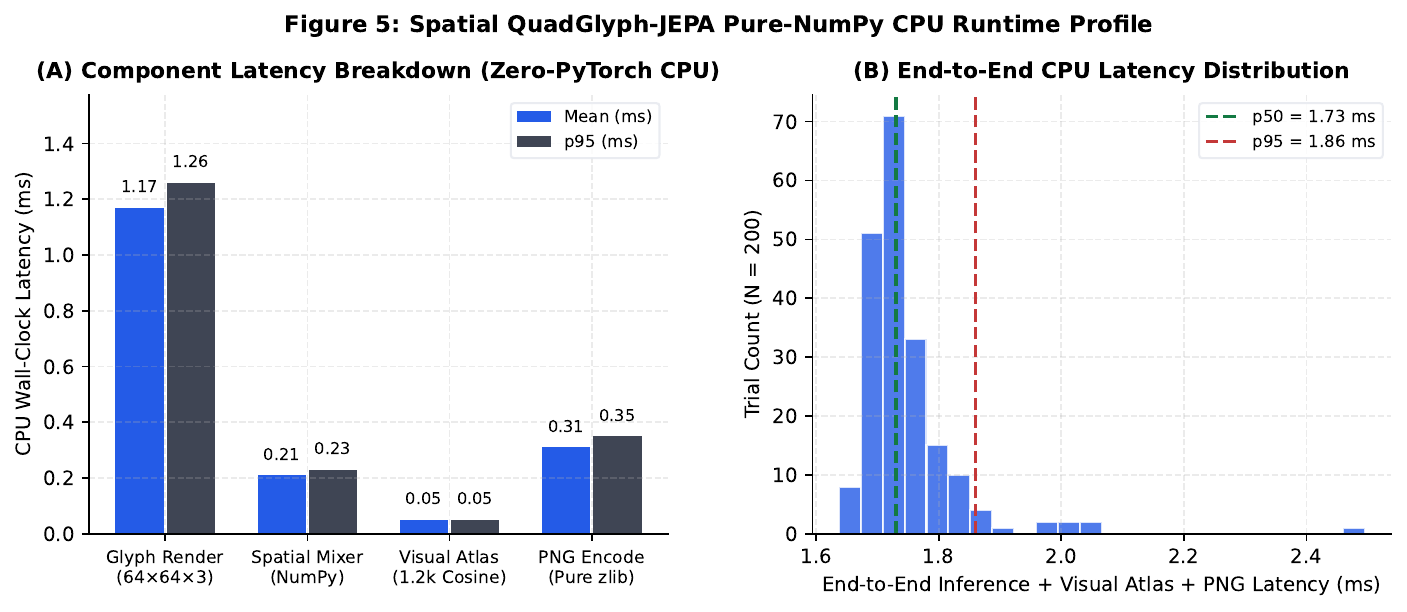}
  \caption{Zero-PyTorch pure-NumPy CPU latency profile for spatial QuadGlyph-JEPA across $N=200$ live trials (standalone p50 $= 1.73\,\text{ms}$, p95 $= 1.86\,\text{ms}$; full fusion p50 $= 1.90\,\text{ms}$, p95 $= 2.47\,\text{ms}$).}
  \label{fig:latency}
\end{figure}

The trained spatial \texttt{PatchMixerEncoder} exports to \path{jepa_model.npz} ($305.7\,\text{KB}$) alongside a 1,200-pattern \texttt{float16} \textbf{Visual Atlas} (\path{visual_atlas.npz}, $148.1\,\text{KB}$) storing exact realized \texttt{outcome\_timestamps} and enforcing $\text{outcome\_timestamp} < \text{query\_date}$ at query time. Over $N=200$ live CPU trials (Table~\ref{tab:latency}, Figure~\ref{fig:latency}), standalone visual inference executes in $1.75\,\text{ms}$ mean ($1.73\,\text{ms}$ p50, $1.86\,\text{ms}$ p95), and the full \texttt{Numeric(25) + PCA-12 + Logistic} fusion scorer executes end-to-end in $1.97\,\text{ms}$ mean ($1.90\,\text{ms}$ p50, $2.47\,\text{ms}$ p95) with zero PyTorch dependency. Two stages in Table~\ref{tab:latency} need definition. The hazard head is the two-logit Stage-2 output layer trained with binary cross-entropy on the upper- and lower-barrier labels; its outputs feed the production display, while portfolio scoring uses the fusion model of Section~\ref{sec:architecture}. Lossless PNG data-URI encoding renders the glyph for the user interface and plays no role in scoring. The $1.75$\,ms total therefore covers glyph synthesis, encoding, atlas retrieval, and display encoding, and the $1.97$\,ms fusion figure adds the \texttt{Numeric(25)}, PCA, and logistic steps.

\begin{table}[ht]
\centering
\caption{Production CPU Latency for Spatial QuadGlyph-JEPA ($N=200$ Live Trials, Zero-PyTorch Pure-NumPy Runtime).}
\label{tab:latency}
\small
\setlength{\tabcolsep}{4pt}
\begin{tabular}{lccc}
\toprule
\textbf{Pipeline Stage} & \textbf{Mean (ms)} & \textbf{p50 (ms)} & \textbf{p95 (ms)} \\
\midrule
4-Quadrant Glyph Synthesis (64$\times$64$\times$3) & 1.17 & 1.16 & 1.26 \\
Spatial PatchMixer + Hazard Head (NumPy) & 0.21 & 0.21 & 0.23 \\
Visual Atlas Top-5 Cosine Retrieval (1,200 twins) & 0.05 & 0.05 & 0.05 \\
Lossless RGB PNG Data-URI Encoding (zlib) & 0.31 & 0.31 & 0.35 \\
\midrule
\textbf{Total End-to-End CPU Inference} & \textbf{1.75} & \textbf{1.73} & \textbf{1.86} \\
\bottomrule
\end{tabular}
\end{table}

\end{document}